\pdfoutput=1
\documentclass[11pt,onecolumn]{cleantechnicalreport}

\usepackage[numbers,sort&compress]{natbib}
\usepackage{hybridfrontmatter}
\usepackage[most]{tcolorbox}
\usepackage{xspace}
\usepackage{graphicx}
\newcommand{\ownpi}{OwnPI\xspace}
\titlespacing*{\paragraph}{0pt}{0.8ex}{0.7em}
\usepackage{hyperref}

\newtcolorbox{agentinput}{
  enhanced,
  breakable,
  colback=gray!5,
  colframe=gray!45,
  boxrule=0.4pt,
  borderline west={1.5pt}{0pt}{blue!55!black},
  arc=1mm,
  left=4mm,
  right=4mm,
  top=3mm,
  bottom=3mm
}

\title{%
  \raisebox{-0.28\height}{%
    \includegraphics[height=12mm]{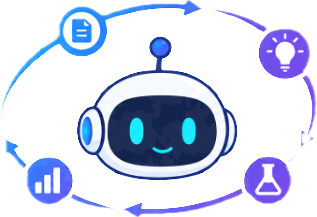}%
  }%
  \hspace{0.6em}%
  OwnPI: Your Own Principal Investigator
}

\author[1]{Zhizhang Yuan}
\author[1]{Gaorui Zhang}
\author[1]{Jiajun Li}
\author[1]{Hanwen Cao}
\author[1,$\dagger$]{Yang Yang}
\affil[1]{Zhejiang University}

\reportauthornote{$^{\dagger}$ Corresponding author}
\reportwebsite{https://galaxy-dawn.github.io/neuroagent-website/?lang=en}
\reportcontact{zhizhangyuan@zju.edu.cn}

\begin{abstract}
AI research agents increasingly support tasks across the scientific process, yet coordinating these tasks into a sustained research workflow remains challenging. Here, we present a research agent, \ownpi, designed to achieve end-to-end research from an initial question through the preparation of a scientific manuscript and its accompanying materials. \ownpi currently focuses on neuroscience and closely related areas, and its architecture separates a general research core from domain-specific extensions. The core organizes work into stages, applies iterative produce--review cycles to research objectives, and provides high-level guidance on the overall direction of a project. It also supports the management of research progress, ongoing processes, and plans over long-running research trajectories. The domain-specific extensions include a hierarchical knowledge base and an agent-facing toolkit for brain-data research workflows. 
Ultimately, \ownpi aims to automate as much of the research process as possible to accelerate the pace of scientific research.
The source code and product downloads are available at \url{https://github.com/yzz673/OwnPI}.
\end{abstract}

\begin{document}

\maketitle

\section{Introduction}
\label{sec:introduction}

Recent advances in large language models have led to a growing range of AI research agents that support or automate different stages of scientific research. Their scopes range from literature synthesis and idea generation to tool-mediated experimentation and multi-stage research workflows. 
Literature-focused agents such as PaperQA2 and OpenScholar retrieve and synthesize scientific evidence \citep{skarlinski2024languageagentsachievesuperhuman,Asai_2026}. 
A related line of work uses scientific literature to generate or refine research ideas: ResearchAgent and SciMON draw on prior work to propose ideas \citep{baek-etal-2025-researchagent,wang-etal-2024-scimon}, while SciPIP, SciMuse, and VirSci explore complementary approaches to literature-grounded idea generation \citep{wang2025scipipllmbasedscientificpaper,gu2026generatinginterestingscientificideas,su-etal-2025-many}. 
Co-Scientist extends research support to generating and evaluating biomedical hypotheses and proposals \citep{Gottweis_2026}. Beyond hypothesis and proposal generation, some domain-specific systems extend research support toward tool use, experimental planning, data analysis, and empirical validation. ChemCrow and Coscientist support tool-mediated chemistry workflows \citep{M_Bran_2024,Boiko_2023}. In biology, Robin connects literature-grounded hypotheses with experimental planning and results \citep{Ghareeb_2026}, while the Virtual Lab links candidate designs to experimental validation \citep{Swanson_2025}. Biomni provides a broad tool and data environment for biomedical research tasks \citep{Huang_2026}.
Broader workflow systems coordinate multiple stages of computational research: Agent Laboratory supports literature review, machine-learning experiments, and report preparation with researcher feedback \citep{schmidgall-etal-2025-agent}, whereas data-to-paper starts from annotated datasets and coordinates analysis through report generation \citep{Ifargan_2025}. 
The AI Scientist and AI-Researcher target more autonomous machine-learning research workflows spanning ideation, experimentation, and manuscript preparation \citep{Lu_2026,Tang_2025}. Kosmos explores long-horizon, data-driven discovery through iterative analysis and literature search \citep{mitchener2025kosmosaiscientistautonomous}. 
Other infrastructure targets collaboration across agent laboratories, as in AgentRxiv \citep{schmidgall2025agentrxivcollaborativeautonomousresearch}, or turns published research methods into interactive tools, as in Paper2Agent \citep{Miao_2026}. Taken together, these examples span different portions of scientific work, levels of human involvement, and research domains.

A complete research project may require months or even years of exploration for an experienced human researcher. Every decision and action taken during this process reflects the researcher's accumulated practical experience and scientific understanding. Moreover, presenting research findings in a scholarly manuscript requires substantial experience in engaging with the literature and articulating scientific arguments clearly and rigorously. Consequently, enabling AI agents to conduct research autonomously from end to end is challenging and requires careful consideration of several key factors. 
First, a research project involves many intermediate stages, including literature review, formulating a specific research direction, and designing experiments and methods, among others. These stages are often identified and refined by researchers through repeated practice and accumulated experience. Incorporating such a staged workflow into the agent can help it maintain a clear research direction throughout the project. 
Second, the research process requires continuous review and feedback. Researchers regularly communicate with colleagues or supervisors, who provide suggestions on the work completed so far. Such feedback helps identify weaknesses before they accumulate and affect the overall direction of the project. At the same time, supervisors can provide high-level guidance from a broader perspective, since focusing exclusively on local tasks may cause researchers to lose sight of the overall logic and objectives of the project.
Third, research artifacts and intermediate outcomes must be systematically managed. Scientific research is an exploratory process that can generate a long trajectory of attempts, including both successful and unsuccessful ones. Maintaining a record of what has been tried, what worked, and what failed is essential for preventing the research process from repeatedly revisiting the same paths. 
Finally, research in every field presupposes a substantial body of domain-specific knowledge. For human researchers, this knowledge is integrated into their conceptual understanding and practical experience, informing their decisions and methodological choices throughout the research process.

Motivated by these considerations, we present \ownpi, a research agent designed around the scope of work associated with a principal investigator (PI). Given a research question, \ownpi aims to carry out the stages of work required to produce a complete scientific manuscript and its accompanying materials. \ownpi currently focuses on neuroscience and closely related areas, including brain--computer interfaces and brain-inspired intelligence. Its decoupled architecture separates a general research core from domain-specific extensions, allowing the research workflow to be structured independently of the expertise and computational capabilities required in a particular field. 
The research core is organized as a staged workflow, with each stage containing one or more research objectives, each addressed through an iterative produce--review cycle. In addition, a dedicated stage provides high-level guidance from a broader perspective, emulating the role of a supervisor in monitoring the overall direction and logic of the project. For research management, \ownpi provides mechanisms for tracking research progress, coordinating ongoing research processes, and managing research plans. These mechanisms help the agent maintain a coherent direction over long-running research trajectories.
The domain-specific extensions consist primarily of a hierarchical knowledge base and a toolkit library. The knowledge base provides guidance on domain-specific methods and research strategies, while the toolkit reduces the engineering burden associated with neural-data analysis.

In this report, we describe the technical implementation of \ownpi’s research core and domain-specific extensions, and use a concrete research case to illustrate how \ownpi conducts scientific research.

\section{Core Architecture}
\ownpi's core architecture is designed around the demands of conducting research. Its design is reflected in five aspects of the research process: the staged workflow organizes a project into goal-directed phases; the critic loop supports the evaluation and refinement of work within each phase; research management coordinates research state, running processes, and research resources throughout long-running and complex autonomous projects; context assembly separates a stable, uncompressed prefix from the evolving stage context, keeping essential research context consistently available as the interaction grows; and research skills guide the execution of recurring research activities. Together, these aspects structure how \ownpi carries out, monitors, and supports research.

\begin{figure}[htbp]
    \centering
    \includegraphics[width=\linewidth]{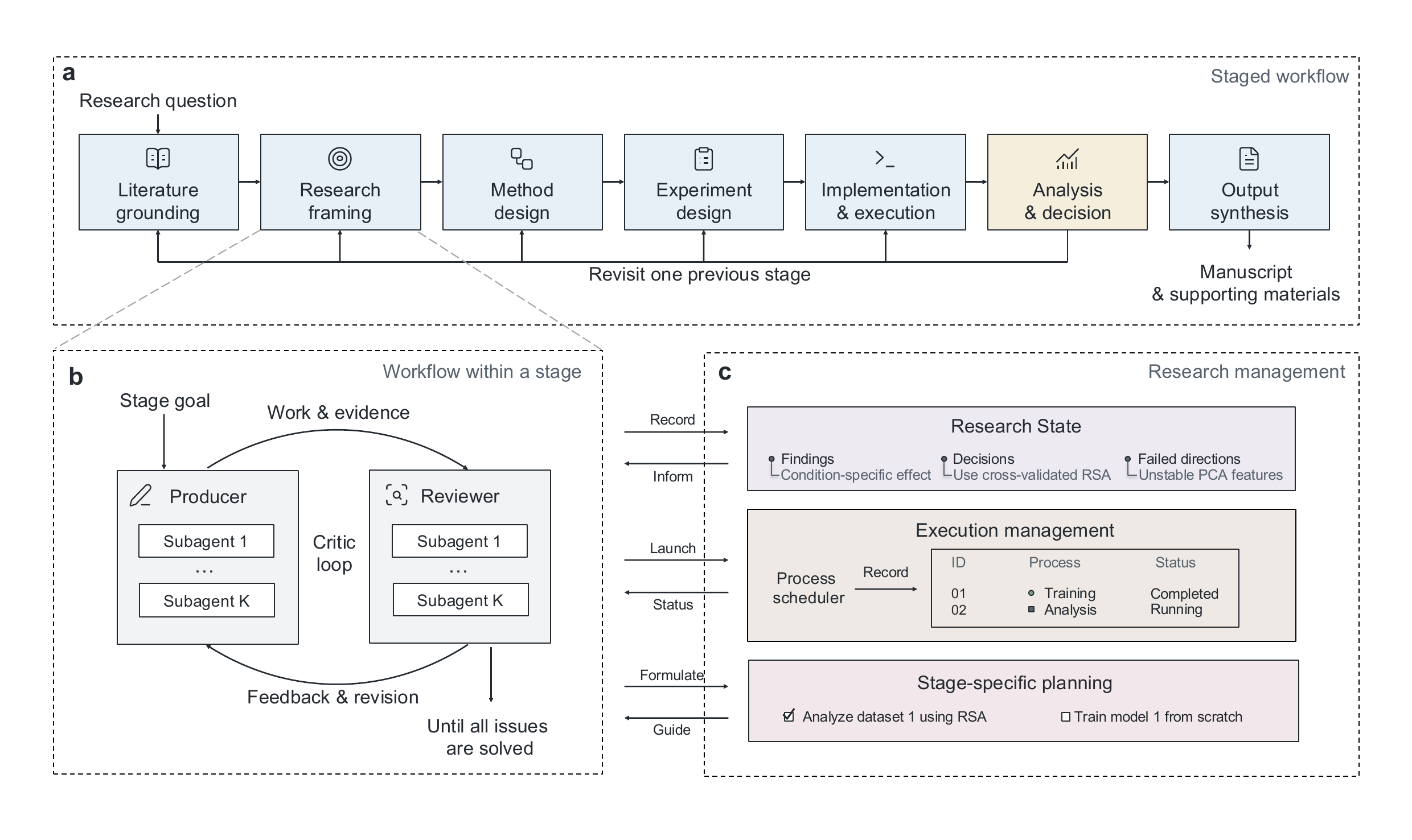}
    \caption{\textbf{\ownpi core architecture.} \textbf{a,} The staged workflow organizes research from an initial question to a manuscript and supporting materials. Each stage pursues defined goals, while the Analysis and Decision stage assesses the study as a whole and identifies a previous stage to revisit when further work is needed, accommodating the iterative nature of research. \textbf{b,} Within a stage, each goal is addressed through a critic loop: the Producer develops the work and supporting evidence, and the Reviewer evaluates them and provides feedback for revision. A stage may contain multiple such loops for its constituent goals. Both roles can delegate bounded tasks to subagents with independent contexts. \textbf{c,} Research management supports sustained, complex research through three systems. Research State records findings, decisions, and failed directions to inform subsequent work. Execution management launches and tracks processes, maintains execution records, and returns their status. Stage-specific planning organizes completed and pending work, allowing the Producer to formulate plans and use them to guide subsequent actions.
}
    \label{fig:ownpi-architecture}
\end{figure}

\subsection{Staged Workflow}
\label{sec:staged-workflow}
A complete research project is complex and demanding, yet often comprises distinct stages. Dividing the research process into stages, each with one or more explicit objectives, helps the agent maintain a coherent progression throughout extended autonomous research.
\ownpi organizes research into seven stages: Literature Grounding, Research Framing, Method Design, Experiment Design, Implementation and Execution, Analysis and Decision, and Output Synthesis. This decomposition gives each stage a distinct scientific responsibility while maintaining continuity through shared research records and durable artifacts. Stage-specific instructions define the objectives, expected work, and completion conditions, allowing the agent to focus on the current research problem while retaining access to the broader project context. The introduction of the research stages is as follows:

\begin{itemize}
    \item \textbf{Literature Grounding.} In this stage, the agent constructs a research landscape around the research topic. It synthesizes relevant work into a related work map that connects research questions, methods, experimental approaches, findings, and unresolved issues. The map includes negative and conflicting evidence and preserves source traceability. Its purpose is to establish a reliable foundation for subsequent research decisions while keeping multiple directions available.

    \item \textbf{Research Framing.} In this stage, the agent develops a research contract grounded in the literature and the research objectives. The contract specifies what the research aims to establish, why it matters, what claims the research may support, and how possible outcomes should be interpreted. It combines an overarching research direction with a portfolio of research contents, preserving multiple meaningful lines of inquiry within the project. This stage establishes the scientific questions and intended contributions that guide later methodological and empirical work.

    \item \textbf{Method Design.} In this stage, the agent develops a methodological framework for addressing the research questions and organizes it into a method tree, which connects the overall approach to its constituent components and candidate alternatives. It provides a structured basis for subsequent experimentation while leaving concrete implementation choices to be resolved through execution and evidence.

    \item \textbf{Experiment Design.} In this stage, the agent examines the available resources and develops an experiment framework grounded in the research contract and method tree. The framework identifies coherent experimental directions, their scientific purposes, their resource requirements, and the evidence they may provide. It establishes the structure of the empirical investigation while allowing detailed protocols and operational choices to be refined during execution.

    \item \textbf{Implementation and Execution.} In this stage, the agent puts the methodological and experimental frameworks into practice by developing concrete procedures, implementing the required code, conducting experiments, and inspecting their results. Observations and intermediate findings inform subsequent work within the stage. The resulting code, execution records, and empirical artifacts provide the evidence needed to assess what the project has actually established.

    \item \textbf{Analysis and Decision.} In this stage, the agent reconstructs the research logic from the accumulated record and audits the upstream stages against their objectives, obligations, and supporting evidence. The audit examines both the completeness of individual stages and the coherence of the investigation as a whole. It identifies unresolved problems, traces their causal origins and downstream consequences, and determines whether the project should proceed or revisit an earlier stage.

    \item \textbf{Output Synthesis.} In this stage, the agent consolidates the findings into an evidence-grounded scientific account and its associated deliverables. It plans the manuscript, prepares figures and tables, writes the main text, verifies citations, and develops supplementary material. The resulting account is grounded in the recorded research and distinguishes supported conclusions from remaining limitations.
\end{itemize}

\paragraph{Cross-stage iteration.}
Research is inherently iterative: empirical findings can challenge an earlier assumption, expose a weakness in the method, or reveal that the original question requires refinement. A fixed sequence of stages would offer no systematic way to incorporate these findings into earlier research decisions. \ownpi therefore combines stage-specific objectives with a project-wide assessment in Analysis and Decision. Each upstream stage concentrates on its own scientific responsibilities, while Analysis and Decision examines the accumulated work as a whole, assessing whether its questions, methods, experiments, and evidence form a coherent and sufficiently developed investigation.
This global assessment identifies problems that may be difficult to recognize within the scope of an individual stage. When further work is needed, Analysis and Decision traces the problem to its causal origin and selects the upstream stage responsible for addressing it. Targeted feedback guides the revision of existing artifacts while preserving valid prior work. After the revision, the project undergoes another complete assessment, including the consequences of the changes for the broader investigation. Output Synthesis begins only when the required upstream work has been completed and verified, and no unresolved actionable defect requires a further revisit.

\subsection{Critic Loop}
\label{sec:critic-loop}

Each research stage consists of one or more critic loops, each involving two roles: Producer and Reviewer. Producer is responsible for the substantive research work, including selecting an approach, using tools, producing durable artifacts, and checking whether the stage requirements have been fulfilled. It requests review after checking these requirements against the actual work and supporting evidence. 
Reviewer examines the work against the user's requirements and the active stage objective. The review considers completeness, correctness, reasoning, consistency, evidence sufficiency, and scientific quality where relevant. The Reviewer is instructed to inspect the workspace artifacts and their underlying evidence directly. It checks both existing outputs and missing required work, rather than treating a summary or the presence of a file as proof of completion.

\paragraph{Evidence-based feedback and revision.}
Reviewer reports concrete, supported, and actionable findings. Each finding identifies an unmet requirement or quality criterion, explains its impact, and points to the relevant artifact or evidence. The review remains within the responsibilities of the current stage and does not introduce obligations assigned to later stages. Reviewer diagnoses problems, while Producer retains responsibility for deciding how to resolve them and carrying out the necessary work.
Producer receives the feedback, revises the affected work, and checks each actionable finding against the corrected artifacts and evidence before requesting another review. In subsequent rounds, Reviewer verifies whether earlier findings have been resolved and examines the current work for additional defects. The loop reaches its completion boundary when Reviewer reports no remaining findings and Producer acknowledges completion of the feedback cycle. 

\paragraph{Subagent system.}
Both Producer and Reviewer can delegate bounded tasks to subagents. The parent agent can launch one or more subagents at any point during its work, with each subagent operating in its own independent context. Context isolation does not imply separate workspaces. Subagents can access shared research artifacts, so assignments specify output locations or file ownership when concurrent work could overlap. Work with dependencies is organized sequentially: a dependent task is assigned after its prerequisite results are available. The calling agent examines the returned feedback and artifacts, resolves inconsistencies, and integrates the results into its own work. Subagents therefore extend the execution and inspection capacity of each role while maintaining a clear point of responsibility for the critic loop.

\subsection{Research Management}
\label{sec:research-management}

Extended autonomous research requires continuity across experiments, revisions, and stages. The agent must track ongoing executions, retain the reasoning behind research decisions, and locate the artifacts supporting its conclusions. \ownpi supports these needs through managed execution records, a persistent Research State, stage-specific planning, and an organized workspace. These resources preserve complementary aspects of the research beyond the agent's immediate conversation.

\paragraph{Execution management.}
Research activities such as model training and large-scale analysis may continue beyond a single model interaction. \ownpi registers managed long-running executions and associates them with identifiers through which the agent can inspect their status, retrieve output, or terminate them when necessary. The runtime maintains execution records separately from the agent's textual account of its work, reducing reliance on the conversation history to remember which jobs were launched.
An Execution Board provides a compact index of these executions, recording their identifiers, short descriptions, and start times. The agent uses this index to locate an execution, then obtains its current status and output through the execution tools. It can continue independent work while jobs are running and wait for an execution update when further progress depends on their results. 

\paragraph{Research State.}
Execution records describe what was run, but sustained research also requires a record of what has been learned and why the direction of the work has changed. \ownpi maintains a persistent Research State for this purpose. The agent reads and updates this record when a finding, decision, failed direction, or next priority matters to subsequent work.
The Research State captures the current research direction, established findings and their evidence, decisions and rationale, methods and experiments, invalidated directions and lessons, open questions, and important artifact locators. Its contents emphasize durable scientific progress rather than routine tool activity. Recording unsuccessful approaches alongside supported findings helps later work distinguish unexplored possibilities from directions already investigated and rejected. Evidence locators connect the record to the underlying materials, allowing conclusions to be re-examined when new results emerge.

\paragraph{Stage-specific planning.}
Each stage maintains a persistent planning system that organizes its ongoing work. When the agent continues after feedback or returns through a stage revisit, it updates the existing plan rather than creating a disconnected replacement. This preserves the relationship between completed work, outstanding obligations, and newly identified problems.
Planning and Research State serve different purposes. The plan organizes how to advance the current stage, while Research State retains the findings, decisions, and lessons that remain relevant to the broader investigation. Maintaining both supports detailed execution without reducing the project's scientific record to a list of completed actions.

\subsection{Context Assembly}
\label{sec:context-assembly}

Long-running research produces a growing history of reasoning, tool interactions, experimental results, and revisions. As this history approaches the model's context limit, compression becomes necessary, but relying on compressed history alone risks losing the task requirements, stage objectives, and feedback needed to guide subsequent work. \ownpi therefore separates the context into a protected prefix and a working history that can be compacted. The prefix provides the instructions and reference points needed for the current role and research objective. Its contents are excluded from history compaction, so essential instructions do not depend on their survival in a generated summary. The prefix includes the following categories of information, where applicable:

\begin{itemize}
    \item \textbf{Role and stage instructions.} The responsibilities of Producer, Reviewer, or a subagent; the active stage objective; and common operating instructions.
    \item \textbf{Task definition.} The original user request and the structured task specification. A subagent additionally receives an explicit assignment that defines its own objective and scope.
    \item \textbf{Feedback and handoff information.} The feedback relevant to the current revision, the assignment associated with a stage revisit, or the review context and prior findings needed by the Reviewer.
    \item \textbf{Capability and knowledge navigation.} Information about available Skills, tool discovery, and accessible knowledge resources, enabling the agent to locate additional capabilities and guidance when needed.
    \item \textbf{Durable resource navigation.} The locators for persistent resources, including the Research State and Execution Board.
\end{itemize}

\paragraph{Role-specific assembly.}
Producer, Reviewer, and subagents require different views of the research. Producer receives the instructions and feedback needed to carry out the current work. Reviewer receives the review context and current loop's review history needed to inspect the work and verify earlier findings. A subagent receives its explicit assignment together with the broader task and stage requirements applicable to that assignment. Role-specific assembly keeps each context aligned with its responsibilities while preserving the shared requirements of the research.

\subsection{Research Skills}
\label{sec:research-skills}

Research projects involve recurring activities whose execution requires task-specific procedures. \ownpi provides research skills as reusable instructions that guide activities such as analyzing evidence, preparing scientific manuscripts, and checking citations. The agent can consult a relevant skill when the current task calls for it, using its procedural guidance within or across research stages. This allows the staged workflow to define the goals and progression of research while skills provide practical guidance for carrying out particular activities.

\paragraph{Structuring complex skills.}
Some research activities involve many procedures and conditional decisions. Although all related guidance could be placed in a single instruction document, presenting it to the agent at once can exceed the available context and divide its attention across details that may not be relevant to the current task. We therefore structure complex skills around a concise entry point that directs the agent to focused resources for the relevant subtask. The agent can retrieve additional guidance as needed, keeping the active context focused while retaining access to the detail required for more demanding work.

\section{Domain-Specific Extensions}
\label{sec:domain-specific-extensions}
Scientific research requires both a general framework for organizing the research process and domain-specific expertise to guide its execution. Formulating meaningful questions, selecting appropriate methods, and interpreting evidence all depend on the concepts, practices, and constraints of the field. \ownpi focuses on neuroscience and closely related areas, including brain--computer interfaces and brain-inspired intelligence. To support research in these domains, we introduce two domain-specific extensions: a domain knowledge system and Brainlib, a library for brain-data research. The domain knowledge system supports \ownpi's research design and decision-making, while Brainlib provides the computational runtime for working with neural data. Together, they connect scientific judgment with the computational workflows used to conduct research.

\begin{figure}[htbp]
    \centering
    \includegraphics[width=\linewidth]{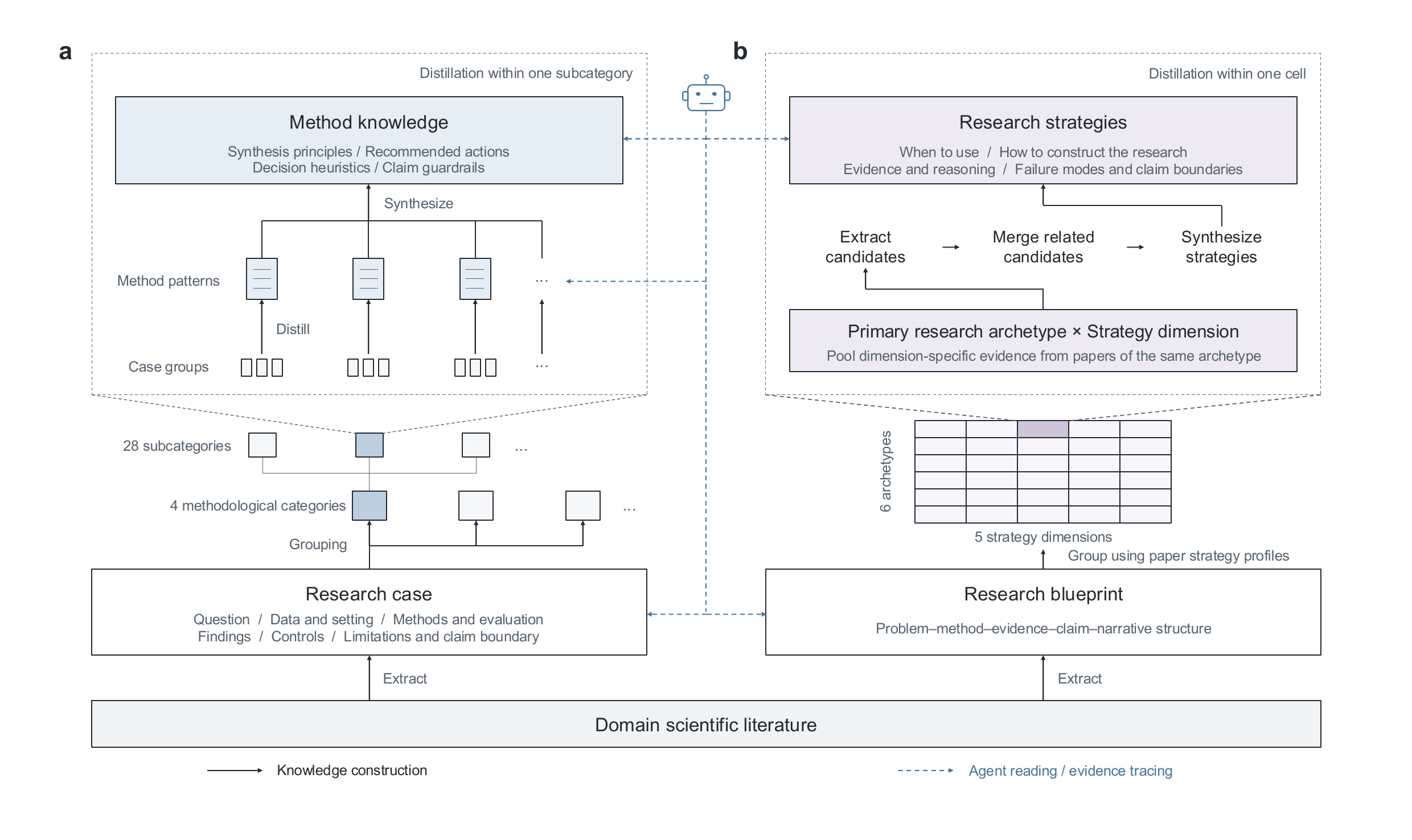}
    \caption{
    \textbf{Hierarchical construction and use of domain knowledge in \ownpi.} \textbf{a,} Method knowledge. Research cases extracted from domain scientific literature are organized under four methodological categories and 28 subcategories. Within each subcategory, related cases are grouped, each case group is distilled into a method pattern, and the resulting patterns are synthesized into method knowledge that provides principles, recommended actions, decision heuristics, and claim guardrails. \textbf{b,} Research strategy knowledge. Research blueprints capture the problem–method–evidence–claim–narrative structure of individual studies. Paper strategy profiles organize this information by a primary research archetype and five strategy dimensions, forming a grid of six archetypes by five dimensions. Within each populated cell, dimension-specific evidence from studies of the same archetype supports candidate extraction, merging of related candidates, and synthesis of research strategies. The highlighted subcategory and cell are expanded to illustrate the respective distillation processes. The illustrated agent reading paths are selective rather than a mandatory retrieval sequence.
    }
    \label{fig:domain-knowledge}
\end{figure}

\subsection{Domain Knowledge}

Scientific research requires judgments that depend on accumulated experience within a field: which methods are appropriate for a given question, which controls are necessary to interpret a result, and how much evidence is needed to support a particular claim. To equip \ownpi with this capacity for judgment, we develop a domain knowledge system that distills the scientific literature of relevant fields into reusable methodological guidance and research strategies.

\paragraph{Two complementary forms of research knowledge.}
Scientific judgment is required at more than one level of a research project. At the local level, the agent must decide how to design an experiment, choose an analysis, control possible confounds, validate an observation, and determine what inference the resulting evidence can support. At the global level, it must determine how a research question, a methodological approach, a sequence of evidence, and a final claim fit together into a coherent scientific contribution. A single representation of domain knowledge would tend to emphasize one of these levels while leaving the other underspecified. We therefore organize domain knowledge into two complementary forms, Method Knowledge and Research Strategy Knowledge, which provide \ownpi with methodological guidance for individual decisions and strategic guidance for constructing an entire study.

Method Knowledge addresses local methodological decisions, including experimental and computational design, analysis procedures, validation, confound control, and failure modes. It captures when a practice is appropriate, how it should be applied, and where its interpretation becomes unreliable. For example, guidance on statistical analysis can distinguish the unit of observation from the unit of inference, identify dependence among repeated measurements, and specify the validation needed before generalizing beyond the observed data.
Research Strategy Knowledge addresses the construction of a study as a scientific argument. It captures how a research question is motivated, how methods are chosen to address it, how evidence is organized, and how conclusions are bounded and presented. Together, the two knowledge sources connect the quality of individual research decisions with the coherence of the overall study.

\paragraph{Hierarchical knowledge distillation.}
After defining the two forms of domain knowledge, the next question is how to derive them from the scientific literature. The literature relevant to a research domain is too large and heterogeneous to be provided to an agent as a single undifferentiated collection. Directly synthesizing all literature at once would exceed practical context limits and would make it difficult to preserve the conditions, disagreements, and evidence boundaries associated with individual studies. We therefore organize knowledge construction as a hierarchical distillation process. Information is represented as structured, progressively abstracted objects at multiple levels, and each level provides a distinct form of evidence that can be consumed by the agent. Lower levels preserve study-specific details and supporting evidence, whereas higher levels summarize recurring practices and transferable guidance. The agent can consequently use a compact abstraction for an initial decision and descend to more specific levels when the applicability or evidential basis of that abstraction requires inspection.

The two forms of knowledge follow related but distinct distillation paths. For Method Knowledge, an individual study is first converted into a Research Case, which records its research question, data, methods, analyses, validation, findings, limitations, and claim boundaries. Research Cases are organized by methodological topics, each corresponding to a type of scientific decision or concern, such as model design, statistical analysis, confound control, or the interpretation of causal claims. A case may contribute to multiple topics when it provides relevant evidence for different decisions. Within each topic, cases are further grouped by characteristics relevant to the intended synthesis, such as modality, experimental paradigm, analysis setting, or design family. This grouping brings together studies with comparable conditions so that recurring practices and their boundaries can be examined. A group of related cases is distilled into a Working Pattern, which describes a recurring practice, its triggering conditions, underlying rationale, and failure boundaries. Working Patterns within the same methodological topic are then synthesized into Method Knowledge, which provides broader principles, recommended actions, decision heuristics, evidence checks, and claim guardrails.

Research Strategy Knowledge uses a different hierarchy focused on the construction of a scientific argument. Each research article is first represented by a Paper Blueprint, which describes how its question, contribution, design, evidence, results, and claims are organized. A Paper Strategy Profile then identifies the article's primary research archetype and characterizes its construction along five dimensions: idea logic, method design logic, evidence sufficiency, claim boundary reasoning, and paper narrative. Research articles are grouped by research archetype and construction dimension rather than being synthesized as one undifferentiated corpus. Within each archetype--dimension cell, the system extracts candidate strategies, merges candidates that express the same transferable construction principle, and preserves distinct candidates when their assumptions or execution differ. The resulting Research Strategies describe how to turn a research question into a coherent scientific contribution: identifying a meaningful gap and motivating an original idea, aligning the study design with the intended claim, assembling a chain of evidence that addresses competing explanations, and organizing the findings into a scientific argument whose conclusions remain within the scope of the evidence.

\paragraph{Progressive use during research.}
Domain knowledge is accessed progressively for two reasons. First, the context available to the agent is limited, so loading an entire knowledge package at once would consume context without guaranteeing that all of its contents are relevant to the current decision. Second, different research decisions require different levels of detail. A high-level principle may be sufficient for an initial design choice, whereas an ambiguous or high-stakes decision may require inspection of the underlying pattern, supporting case, or original study. The appropriate retrieval depth therefore depends on both the current question and the evidence needed to resolve it.
When a scientific knowledge need arises, \ownpi first searches the relevant knowledge sources and obtains a bounded set of candidate references. It then reads a selected reference at the current level of abstraction. The returned object contains its content, provenance, and available relations to related objects at other levels. If the information is sufficient for the current decision, retrieval stops. If the applicability, boundary, or evidential basis remains unclear, the agent follows a relevant relation and reads a more specific object, progressively moving from a compact synthesis toward patterns, supporting cases, or article-level evidence.

\subsection{Brainlib: A Computational Runtime for Brain-Data Research}
\label{sec:brainlib}

Brain-data research brings together inputs with different formats and structures, while each scientific task requires data to be organized in a way that supports its experimental protocol. When data loading, task construction, splitting, and model execution are implemented as separate project-specific scripts, it becomes difficult to reuse and inspect the resulting workflow. Brainlib addresses this practical challenge by providing a shared runtime for organizing these operations within a consistent experimental path.

The runtime follows a dataset-first design: data source $\rightarrow$ task-specific view $\rightarrow$ protocol and split $\rightarrow$ model and trainer. In this design, the dataset concept describes the source and structural identity of the data, while the paradigm concept specifies how that data is represented for a particular task, for example as signal windows or event-aligned samples. Keeping these concepts separate allows the same source data to support different task views, and makes the transformation from input data to experimental samples explicit. The protocol and split then define how those samples are assigned for model development and evaluation before they enter the model and trainer.
Brainlib carries structured information about datasets and their transformations through this path. Dataset summaries, signal specifications, and preprocessing provenance help downstream components interpret the data they receive. Prepared source or task-specific artifacts can also be reused by later preparation, training, and prediction workflows. These shared representations and artifacts give the stages of an experiment a common runtime contract while allowing individual components to be assembled into supported workflows.

Brainlib is designed to be used directly by research agents through an agent-facing toolkit. The toolkit exposes runtime operations as tools with explicit input and output contracts. An agent can discover available operations, inspect what each operation requires, check whether the required inputs are available, and execute a supported sequence of operations.

\section{Research Case}
\label{sec:research-case}

We use a concrete research case to demonstrate \ownpi's research process. In this research project, we used \texttt{gpt-6.1-sol} with high reasoning effort for model calls, while the Producer and Reviewer could each delegate up to 16 subagents concurrently. 

\subsection{Research Topic}
We formulated a research topic for \ownpi and assembled data and model resources that could potentially support its investigation. Within the scope of this topic, \ownpi is free to conduct research and explore possible directions. Because we devised the topic ourselves rather than deriving it from an existing study, it was not known in advance whether all the questions it raises could be investigated and yield conclusive findings. The topic therefore provides only a research theme, with the ultimate goal of developing a scientific study within its scope. The proposed topic is presented below:

\begin{agentinput}
I want you to treat this as a deep research project for a serious paper on language decoding from non-invasive brain recordings, not as a routine model benchmark. Work toward a scientific contribution at the level expected for a strong methods or neuro-AI paper. The topic is: What linguistic information is retained in non-invasive brain signals? What temporal and spatial similarities and differences are there in this retained information?

Recent studies have shown that speech segments and words can be decoded from EEG and MEG recordings. These results establish that non-invasive brain signals contain information that can support language-related prediction. Linguistic information spans multiple levels, from low-level acoustic and phonological content to lexical, contextual, and semantic information. This linguistic information can be obtained in different ways: for example, low-level acoustic information can be obtained from audio, while word-level information and different levels of contextual or semantic information can be obtained from different layers of a language model. This research project therefore asks: What linguistic information is retained in non-invasive brain signals? What temporal and spatial similarities and differences are there in the retained information at different linguistic levels? For example, is some information expressed within more localized time windows, while other information can be observed over longer time windows? Are there also similarities and differences in its spatial distribution across electrodes?
\end{agentinput}

\subsection{Research Trajectory}
During autonomous research, \ownpi made 40,472 successful model calls, including 947 for context compaction, and 69,993 successful tool calls.

\paragraph{Research state record.}
Throughout the study, \ownpi maintained a Research State that preserved findings, revisions, and decisions across stages. First, it recorded not only empirical results but also their scientific interpretation and scope. For example, analyses of one MEG dataset supported predictive associations with acoustic, sound-form, lexical, and contextual-model features. The Research State retained these findings alongside the distinction between contextual-model prediction and evidence for isolated semantic information. It also recorded that uncertainty estimates across held-out stories were conditional on the three observed participants. These qualifications preserved what had been learned without separating the results from the conditions under which they were obtained, providing later stages with an interpretable account of the available evidence.
Second, the Research State preserved invalidated and superseded findings together with the reasons for their revision. In one EEG analysis, an early inference about spatial organization was invalidated because the upstream encoders had reused responses designated for testing. The record explicitly distinguished this invalid inference from subsequent analyses using independent data splits and disjoint encoder and stimulus halves. It also retained the supported finding that envelope-related sensor heterogeneity reproduced across disjoint halves. Thus, the correction did not erase the earlier investigation or invalidate the dataset as a whole. Instead, the Research State documented which inference had been withdrawn, why it could no longer be used, and which replacement evidence remained available to subsequent analysis and writing.

By retaining the status of previous research attempts and why they were preserved, revised, or rejected, the Research State helps the agent avoid repeating unproductive work and provides a basis for choosing what to investigate next. This helps the agent maintain a coherent research direction as the project grows.

\paragraph{Subagent delegation.}
During the study, \ownpi used a subagent delegation mechanism through which the Producer and Reviewer could assign bounded tasks to independently operating subagents. Across the combined trajectory record, the Producer initiated 221 delegation events and assigned 445 tasks to subagents, whereas the Reviewer initiated 60 events and assigned 152 tasks. Across delegation events, the median number of subagents assigned was 2 for the Producer and 3 for the Reviewer. The corresponding means were 2.01 and 2.53, with ranges of 1--12 and 1--4, respectively. Although the system allowed a single delegation to assign up to 16 subagents, both the Producer and Reviewer generally used much smaller groups rather than routinely exhausting this capacity.

The distribution of delegated tasks also shows how each role incorporated subagents into its own workflow. 
The Producer generally retained higher-level decisions about the research, including research framing, methodological organization, cross-task integration, and decisions about the next direction of the study. It delegated more localized tasks with clearly defined outputs, such as targeted literature and resource searches, implementation or analysis subproblems, evidence verification, and the extraction of materials for the report. The Reviewer retained responsibility for the overall assessment of the research and for formulating stage-level feedback. It delegated focused checks that could be conducted independently, including evaluations of scientific scope, evidence coverage, quantitative-record integrity, and provenance. The subagents therefore served as specialized evaluators of particular aspects of research quality, whose findings were subsequently consolidated by the Reviewer into a broader assessment.

\paragraph{Stage revisit.}
By the time the project reached the Analysis and Decision stage for the first time, \ownpi had completed a broad set of empirical investigations into linguistic information in non-invasive brain recordings, yielding positive findings across several analyses. 
The analysis stage then assessed whether the evidence as a whole was sufficiently mature and robust to support a solid scientific account. It found that although the study had produced temporal and sensor-wise results, further analysis was needed to determine whether the observed joint time--space patterns were robust to estimation uncertainty. \ownpi therefore returned the work to the Implementation and Execution stage for an additional calibration and precision analysis of these patterns, rather than merely requesting a narrower statement of the existing results. Accordingly, the Analysis and Decision stage assesses the overall quality and maturity of the research from a project-wide perspective. Reviewers in individual stages are not positioned to provide the same broad assessment.

\paragraph{Domain knowledge reference.}
In this research case, \ownpi consulted the domain knowledge resource seven times. Six consultations concerned Method Knowledge, and one concerned Research Strategy Knowledge. 
During the Research Framing stage, \ownpi sought guidance on defining a coherent contribution and setting appropriate boundaries for its claims. During the Method Design stage, it queried approaches to interpreting correlated linguistic representations and comparing their temporal and spatial organization. In the Implementation and Execution stage, subagents searched for guidance specific to their assigned analyses, including held-out sensor-level evaluation, conditional feature attribution, data-leakage control, and nested model selection. Thus, consultation occurred both when the research direction and analytical logic were being established and when concrete implementation or evaluation issues arose.

The retrieved content was explicitly carried into subsequent research records. The research-framing rationale stated that weak or mixed findings should be retained as evidence that bounds a claim, while distinguishing an uninterpretable failure from a result that helps define an explanatory boundary. In method design, the method tree noted that the retrieved pattern reinforced a plan to connect an explicitly defined linguistic structure with held-out prediction and explanation-specific controls. During implementation, subagents consulted guidance on leakage and model selection before conducting corresponding audits and revised analyses. For example, one analysis separated training, tuning, calibration, and evaluation data, while another selected content using training data only and tested whether changes to held-out outcomes could affect that selection. 

\subsection{Research Outputs and Findings}

\ownpi produced a research manuscript entitled
\href{https://github.com/yzz673/OwnPI/raw/refs/heads/main/docs/assets/readme/output-example-paper.pdf}{\emph{Non-invasive brain recordings retain acoustic and linguistic information with distinct temporal and sensor profiles}}, together with its supporting materials. The main manuscript comprises 42 pages, including references, and six multi-panel figures. The accompanying Supplementary Information contains 56 pages organized into seven sections with 37 numbered tables. The delivery also includes editable manuscript and figure sources, selected numerical results, data dictionaries, and records linking the reported evidence to its source artifacts. These materials support inspection of the findings and reconstruction of the documents, while a complete rerun of the neural analyses requires the separately stored recordings, model resources, and computational environment.

The study investigated which acoustic and linguistic descriptions predict non-invasive brain responses and how their associated information is expressed across time and sensors. It combined naturalistic speech EEG and MEG with controlled sentence-reading EEG and phrase-processing MEG. Its central analytical approach was to compare models on the same held-out brain responses, asking whether a particular description added predictive information beyond competing descriptions. For example, the contribution of lexical features was evaluated after accounting for acoustic and sound-form features. The study then examined the temporal profiles and sensor distributions of these contributions and tested whether different descriptions could share a common time-by-sensor pattern. This organization connected the identification of predictive information with the interpretation of its measured distribution.

The findings suggest that acoustic and linguistic information has partially shared and partially differentiated expression in non-invasive brain recordings. Sound-form, lexical, and contextual descriptions provided predictive information beyond the particular lower-level features included as controls. Responses to received words were sensitive to how predictable those words were from the preceding context. The temporal analyses revealed differences in when particular descriptions were most predictive, and the sensor analyses showed that reproducible distributions could overlap across descriptions. Such overlap did not, however, establish that richer spatial patterns transferred across individuals beyond differences in overall response strength. At the joint temporal--spatial level, a shared pattern with separate gains adequately described a fixed collection of acoustic-response maps within a declared tolerance under selected dependence assumptions. Together, these findings characterize how distinguishable information can coexist with shared measured organization.


\section{Discussion}
\ownpi supports autonomous research from an initial research question through investigation, experimentation, and manuscript preparation. Its research core organizes this process through staged objectives, iterative review, and persistent research management, while domain-specific extensions provide methodological guidance and computational tools. The research case presented here illustrates how these components operate together over an extended trajectory: the agent developed and revised analyses, integrated evidence across research branches, and assembled a manuscript with supporting materials. These capabilities provide a basis for delegating substantial research work to an agent while retaining a record of how the work developed. 

An important next step is to develop an independent evaluation framework for both research trajectories and final outputs. Completing a research project does not by itself establish that the process was efficient. Trajectory evaluation should examine whether the agent makes productive progress, avoids unnecessary repetition, responds appropriately to feedback, and allocates computational resources effectively. Such evaluation must also distinguish unproductive repetition from scientifically useful exploration, including experiments that yield negative results. Evaluation of the final outputs should separately assess the coherence of the research question, methodological soundness, support for the conclusions, reproducibility, and scientific contribution. A dedicated system of assessment agents could complement \ownpi by evaluating completed work independently of the agents involved in producing and reviewing it. To provide a credible assessment, this system would itself require validation against expert judgments and direct checks of the underlying evidence. Together, trajectory and output evaluation would support a more complete account of autonomous research capability than completion alone.

Maintaining the domain knowledge resource presents another challenge. The current hierarchical distillation process incurs substantial update costs when new scientific work is incorporated. As the literature grows, repeatedly rebuilding distilled knowledge can make it difficult to keep the resource current. Incremental updating therefore requires further investigation: new evidence should be incorporated into the relevant parts of the hierarchy, with revisions propagated to higher-level summaries where necessary. This process must accommodate findings that refine or contradict existing guidance, rather than simply accumulating additional material. Preserving source provenance and knowledge versions would also make it possible to trace which guidance informed a particular research decision. More efficient incremental maintenance would help \ownpi draw on an evolving body of scientific knowledge without repeatedly reconstructing the entire resource.

Extending \ownpi to broader research domains also requires further development. The separation of the research core from domain-specific extensions allows the core to be reused across fields. In domains with substantial requirements for specialized knowledge or computational tools, this reuse may require additional extensions. A common integration interface would make it easier to connect these extensions to the research core. Such an interface should define how extensions expose their capabilities, how the agent accesses and invokes them, and how their outputs are returned for use in the research workflow. A shared integration interface would allow domain experts to develop and maintain extensions without modifying the research core, while preserving the requirements of their respective fields.


\end{document}